\documentclass[lettersize,journal]{IEEEtran}
\usepackage{amsmath,amsfonts}
\usepackage{algorithmic}
\usepackage{algorithm}
\usepackage{array}
\usepackage[caption=false,font=normalsize,labelfont=sf,textfont=sf]{subfig}
\usepackage{textcomp}
\usepackage{stfloats}
\usepackage{url}
\usepackage{verbatim}
\usepackage{graphicx}
\usepackage{cite}
\usepackage{booktabs}
\usepackage{multirow}
\usepackage{cleveref}
\usepackage[table,xcdraw]{xcolor}
\usepackage{graphicx}
\usepackage{amsmath}
\usepackage{amssymb}
\usepackage{booktabs}
\usepackage{xcolor}
\usepackage{multirow}
\usepackage{makecell}
\usepackage{wrapfig}
\usepackage{colortbl}
\usepackage{tikz}

\definecolor{darkgreen}{HTML}{11823b}
\definecolor{green}{HTML}{48bf53}
\definecolor{lightgreen}{HTML}{91f086}

\definecolor{lightred}{HTML}{F6BDC0}

\definecolor{gold}{HTML}{FBF2D2}
\definecolor{silver}{HTML}{DDDDDD}
\definecolor{bronze}{HTML}{EED2B8}

\definecolor{goldD}{HTML}{D9AE13}
\definecolor{silverD}{HTML}{909090}
\definecolor{bronzeD}{HTML}{9A5F26}

\definecolor{MS}{HTML}{b85450}
\definecolor{optical}{HTML}{6c8ebf}
\definecolor{student}{HTML}{1c8d39}
\definecolor{augs}{HTML}{9673a6}

\definecolor{falseNeg}{HTML}{1E88E5}
\definecolor{falsePos}{HTML}{E4AD06}
\newcommand{\medal}[3]{\tikz[baseline=(char.base)]{\node[rounded corners=2pt,fill=#1,draw=#2,inner sep=1.5pt](char){#3};}}

\newcommand{\bm}[2]{
    \ifcase#1\or
      {\medal{gold}{goldD}{\textbf{#2}}}
    \or 
      {\medal{silver}{silverD}{#2}}
    \or 
      {\medal{bronze}{bronzeD}{#2}}
    \else 
      #2
    \fi\ignorespaces
}
\begin{document}

\title{Rethinking Semantic Segmentation Strategies for Earth Observation Foundation Models}

\author{Filip Wolf, Blaž Rolih, Luka Čehovin Zajc
\thanks{The authors are with the University of Ljubljana, Faculty of Computer and Information Science, 1000 Ljubljana, Slovenia, while Filip Wolf performed this research also while at Rudolfovo, 8000 Novo mesto, Slovenia (email: filip.wolf@fri.uni-lj.si)}
}

\markboth{IEEE TRANSACTIONS ON GEOSCIENCE AND REMOTE SENSING}%
{Wolf \MakeLowercase{\textit{et al.}}: Towards Improving}

\maketitle

\begin{abstract}
Foundation models are increasingly used as pretrained backbones for dense prediction tasks in Earth observation, such as segmentation, where downstream adaptation is commonly performed by attaching large hierarchical decoders, such as UPerNet, to backbone features. While often effective, this design inherits assumptions from classical segmentation pipelines, namely that the extracted features are already well-suited to the downstream task. In this work, we show that this is not always the case across diverse Earth observation semantic segmentation tasks. We therefore revisit the downstream adaptation stage of foundation models for Earth observation segmentation and investigate whether such heavy decoder architectures are necessary. We propose a lightweight adaptation framework that augments the backbone with a detail-oriented input encoding module and an efficient segmentation head that integrates these features with pretrained foundation model representations. Compared with commonly used decoder-based approaches, the proposed design requires significantly fewer additional parameters while maintaining strong computational efficiency. Extensive experiments across seven optical and multispectral Earth observation segmentation datasets and multiple backbone architectures show that the proposed approach consistently outperforms standard UPerNet-based fine-tuning while requiring substantially less memory and compute. These results suggest that effective adaptation of foundation models for Earth observation should prioritize efficient feature upsampling and detail-oriented input encoding over increasingly complex decoder architectures. Code: \textcolor{magenta}{https://github.com/wolfilip/FMRefineSeg}.
\end{abstract}


\section{Introduction}

\IEEEPARstart{I}{n} the past decade, foundation models have become a central paradigm in deep learning, enabling the reuse of large-scale pretrained representations across a wide range of downstream tasks~\cite{Radford2021LearningTV,Kirillov2023SegmentA,oquab2024dinov}. The idea that a single pre-trained model could be used for different end tasks with little to no additional training overhead promises to democratize large model development and conserve resources~\cite{bommasani2021opportunities}. As such, foundation models show great promise for Earth Observation (EO), a field where abundant unlabeled data are generated by numerous satellites and aerial acquisition platforms. Consequently, recent work has explored both vision foundation models (VFMs) trained on large-scale image corpora~\cite{oquab2024dinov,simeoni2025dinov3} and Earth observation foundation models (EOFMs) pretrained directly on remote sensing data~\cite{satmae2022,reed2023scalemae,fuller2023croma,Mendieta2023TowardsGF,wang2025towards,wolf2026brewing}, building upon existing architectures for processing visual data~\cite{dosovitskiy2021an}. While these approaches differ in pretraining strategy, they largely share a \textit{common downstream adaptation pipeline}.

For dense prediction tasks such as semantic segmentation, foundation models are typically adapted by attaching a large hierarchical decoder to the pretrained backbone features. This design, inherited from classical segmentation architectures, assumes that the backbone provides sufficiently rich semantic representations and that the decoder progressively recovers spatial detail and refines predictions. However, this is not always true, especially in EO, where many downstream tasks may require substantially different information (e.g., additional spatial details or information from various channels) that may not be fully present in the encoder features due to task-agnostic pretraining. Additionally, pre-training masked image modeling (MIM) techniques such as MAE~\cite{He2021MaskedAA} and ViT-based architecture~\cite{dosovitskiy2021an}, commonly used in EOFM training, are known to prioritize patch-wide representations, abandoning spatial high-frequency details needed for accurate per-pixel predictions. As a result, improving performance often requires \textit{encoder} fine-tuning, which is undesirable in the FM paradigm~\cite{balestriero2024how}.

\begin{figure}[t]
  \centering
   \includegraphics[width=\linewidth]{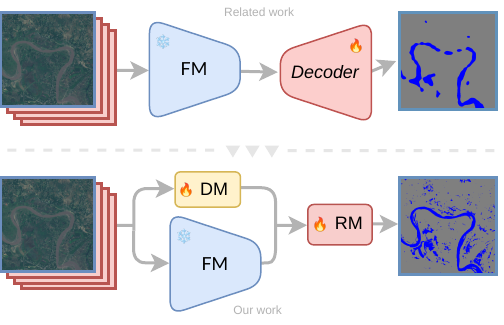}
   \caption{\textbf{A schematic illustration of the difference in classical FM adaptation to dense semantic segmentation tasks and our proposed approach.} In contrast to a decoder-centric approach adopted as the de facto standard in recent work (top), we propose a lightweight Detail Module (DM) inspired by feature adapters, along with a Refinement Module (RM) that combines task-specific details with overall semantic information from an FM encoder (bottom). This kind of FM adaptation produces much more detailed results at a fraction of the size of the model dedicated to the downstream task.}
   \label{fig:architecture}
\end{figure}

In this work, we investigate whether there is another way to leverage foundation models for EO semantic segmentation. We argue that even while using strong semantic representations learned during pretraining, decoders may be limited by features that are not sufficiently aligned with the downstream task. Therefore, a complex decoder may even be redundant and prone to overfitting. We observe that two key challenges remain insufficiently addressed: (i) aligning the input representation with the requirements of the downstream EO task, such as missing modality integration, and (ii) efficiently restoring spatial resolution from pretrained features without introducing excessive model complexity.

To address these challenges, we propose a lightweight adaptation framework inspired by recent work on feature upsampling~\cite{chambon2025naf}. The proposed concept departs from a decoder-centric design and combines FM features with a detail-focused module that captures fine-grained information directly from the source image. We further replace the hierarchical decoder with an efficient feature-refinement mechanism that maps extracted features to a required semantic segmentation map. This design shifts the focus of adaptation from complex decoding to efficient feature lifting and input alignment, resulting in a significantly more parameter-efficient architecture. Specifically, our contributions are twofold:

\begin{itemize}
    \item We introduce a lightweight encoder, the \textit{Detail Module} (DM), that uses input images to directly reintroduce missing details into existing FM backbones. It can also introduce additional modality information (e.g., multispectral) that the FM does not originally support.
    \item We propose a lightweight \textit{Refinement Module} (RM) to replace current bulky segmentation heads commonly used in FMs, such as UPerNet, thereby improving speed and performance.
\end{itemize}
    
We validate the proposed approach through extensive experiments on seven challenging EO segmentation datasets, comparing it against widely used UPerNet-based~\cite{xiao2018unified} adaptation strategies and fully trained baselines. We increase average performance by 5.75 and 7.85 points over the baselines, greatly improving their performance and achieving the highest score among the tested methods. The results demonstrate that the proposed adaptation strategy consistently outperforms existing approaches while requiring substantially fewer additional parameters and maintaining comparable inference efficiency. Importantly, our findings indicate that the performance limitations of current pipelines do not primarily stem from insufficient backbone representations, but from suboptimal downstream adaptation design. This suggests that effective use of foundation models in Earth observation should move beyond heavy decoder-centric architectures and instead focus on lightweight, task-aware mechanisms for input alignment.

\section{Related Work}

\noindent\textbf{Vision Foundation Models.} 
General-purpose Vision Foundation Models (VFM) and Vision Language Models (VLM) have proven effective backbones for further fine-tuning. This is largely due to a key commonality between these models: extensive pretraining on large image corpora and careful data curation~\cite{radford2021learning,kirillov2023segment,oquab2024dinov,simeoni2025dinov3}. Recent large VFMs, such as DINOv2~\cite{oquab2024dinov} and DINOv3~\cite{simeoni2025dinov3}, were trained on more than $100$ million curated images and have consistently improved results across various domains~\cite{baharoon2023evaluating,wanyan2024extending}, with DINOv3 demonstrating a strong focus on the EO domain. The development of VFMs pushes boundaries not only in terms of methodology but also in protocols for input data collection and preparation. Effectively leveraging the strong general representations in VFMs is a significant asset across many specialized domains, including EO.\\

\noindent\textbf{Earth Observation Foundation Models.} In recent years, we have seen the rise of Earth Observation Foundation Models (EOFM). Most methods employ Masked Image Modeling (MIM) techniques such as MAE~\cite{He2021MaskedAA} to learn useful representations from images~\cite{reed2023scale,cong2022satmae,li2024masked,wang2025towards,mendieta2023towards,xiong2024neural,astruc2024omnisat}. Less common approaches explore alternative representation learning techniques, such as contrastive learning (CL)~\cite{tseng2025galileo,danish2025terrafm,fuller2023croma,do2025robsense,fayad2025dunia,waldmann2025panopticon}, JEPA~\cite{astruc2025anysat}, and diffusion~\cite{khanna2024diffusionsat,jia2025can}. Among the first methods to utilize EO data to pre-train a large foundation model using MAE were RingMo~\cite{RingMo}, SatMAE~\cite{satmae2022}, and RVSA~\cite{Wang2022AdvancingPV}. To improve performance, some methods are trained with an awareness of object scale in EO scenes, an important trait in EOFMs. In particular, Scale-MAE~\cite{reed2023scalemae} uses ground sample distance-aware positional encodings (GSDPE) to represent scale in images and achieves impressive results. Cross-Scale MAE~\cite{tang2023cross} combines CL with MIM to enhance performance by using images of different sizes to simulate scale. Methods such as MA3E~\cite{li2025masked} have achieved impressive results by incorporating object rotation into their pretraining paradigm. Recently, TerraFM~\cite{danish2025terrafm} and SatDiFuser~\cite{jia2025can} have used modern representation learning techniques on diverse input data to achieve strong results. Another prominent approach is to combine different sensors, such as radar or near-infrared, to improve performance. Some of the most notable methods in this regard include Presto~\cite{tseng2023lightweight}, CROMA~\cite{fuller2023croma}, msGFM~\cite{Han_2024_CVPR}, and OmniSat~\cite{astruc2024omnisat}.

Some methods also utilize VFMs to improve results. GFM~\cite{Mendieta2023TowardsGF} uses ImageNet~\cite{ImageNet} weights to initialize a Swin-based~\cite{swin} teacher-student model and trains it on RS data. DINO-MC~\cite{wanyan2024extending} modifies the DINO architecture to pre-train on satellite imagery. SoftCon~\cite{wang2024multilabelguidedsoftcontrastive} trains a DINOv2-initialized Siamese network in a contrastive fashion. The recently proposed Copernicus-FM~\cite{wang2025towards} combines MIM-style pretraining with DINOv2-based distillation, while DEO~\cite{wolf2026brewing} combines CL-style pretraining with DINOv3 distillation.\\

\noindent\textbf{Feature Enhancing} There has been some previous work on enhancing pre-trained features for dense prediction tasks. ViT-Adapter~\cite{chen2023vision} and ViT-CoMer~\cite{xia2024vit} combine convolutional and ViT~\cite{dosovitskiy2021an} features to improve performance on dense tasks. Most recently, LiFT~\cite{LiFT} and FeatUp~\cite{fu2024featup} use a simple encoder-decoder convolutional network to improve extracted ViT features without modifying the original backbone. Most recently, methods such as AnyUp~\cite{wimmer2026anyup}, JAFAR~\cite{couairon2025jafar}, NAF~\cite{chambon2025nafzeroshotfeatureupsampling}, and UPLiFT~\cite{walmer2026uplift} have further advanced the state-of-the-art. In contrast to related work, which treats feature enhancement as a separate pretraining phase, we integrate it into the downstream task adaptation process, leveraging the available parameters for domain knowledge.\\

\begin{figure*}[t]
  \centering
   \includegraphics[width=\linewidth]{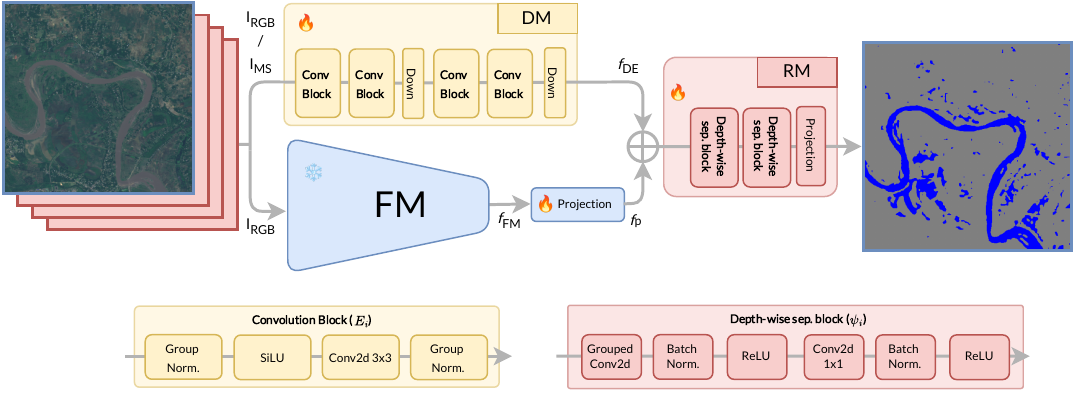}
   \caption{\textbf{General architecture of our method}. The trainable lightweight Detail Module (DM) enhances frozen backbone features with fine-grained and missing-modality information. The resulting features are passed to the trainable Refinement Module (RM) to obtain a final segmentation map.}
   \label{fig:structure}
\end{figure*}

\section{Preliminaries}
\label{sec:preliminaries}

\noindent\textbf{UPerNet}~\cite{xiao2018unified} is a backbone-agnostic segmentation head that unifies global context with multi-scale feature fusion by coupling a Pyramid Pooling Module (PPM) with a Feature Pyramid Network (FPN), yielding predictions that combine coarse semantics with fine spatial detail. The PPM captures image-level priors by summarizing the deepest feature map over several coarse grids and combining it with shallower backbone layers. The FPN then builds a top-down, laterally connected hierarchy so that strong semantics from deep layers are propagated to shallower and higher-resolution maps. It then resamples all pyramid levels to a common scale, fuses them, and predicts per-pixel logits to jointly leverage detail and context. Because it only assumes a set of multi-stage features, UPerNet plugs into both CNN and transformer backbones and remains a strong, modular baseline for dense prediction across datasets commonly used across numerous EOFMs~\cite{jia2025can,rolih2025btc,MTP,wolf2026brewing,mendieta2023towards}.

\section{Method}
\label{sec:method}

Our aim is to improve the performance of frozen FM backbones that produce features at a resolution considerably lower than the input resolution. For evaluation, we focus on the dense EO task of semantic segmentation. With this in mind, we introduce two innovations. We first propose the Detail Module (DM) to reintroduce missing high-frequency information into backbones from input images. As an additional feature, DM can introduce multispectral knowledge into backbones that only process optical (RGB) inputs. Second, instead of using standard UPerNet~\cite{xiao2018unified} as the segmentation head, we introduce a simple, lightweight Refinement Module (RM) that is more than $30$x smaller than UPerNet, while achieving superior performance. In the following sections, we give a detailed explanation of our methodology. 

\subsection{Method overview}

Our method can process either RGB-only or full multispectral images. The Detail Module always receives all available data from an image, while the FM receives only the data it can process. For simplicity of explanation, from here on, we assume the FM can process only RGB inputs (as is the case for strong general FMs like DINOv3) and that the input image is multispectral, meaning that the RGB bands are extracted from the full MS image. Formally:
\begin{equation}
\text{I}_\text{MS} \in \mathbb{R}^{d \times h \times w}, \quad \text{I}_\text{RGB} \in \mathbb{R}^{3 \times h \times w}, \quad \text{I}_\text{RGB} \subset \text{I}_\text{MS},  
\end{equation}
where $d \in [4,13]$ for Sentinel-2 imagery, and $h \times w$ is the image resolution. For bands with differing spatial resolutions, as is the case for Sentinel-2, the lower resolution bands are bilinearly upsampled to higher resolution bands (e.g., from 20m to 10m), as is standard in related work~\cite{lacoste2023geo}.

Initially, a multispectral image $\text{I}_\text{MS}$ is passed to our Detail Module, and its RGB subset $\text{I}_\text{RGB}$ is passed to the FM. We then extract two feature sets: features $f_\text{FM}$ are extracted from the last layer of the frozen FM backbone, and are then projected to a smaller feature dimension $f_\text{p}$ (blue in \Cref{fig:structure}). $f_\text{p}$ are characterized by a coarse resolution but strong general image understanding. Features $f_\text{DM}$ are extracted using the trainable DM (yellow in \Cref{fig:structure}) and entail dense local information. Formally,
\begin{equation}
\begin{gathered}
f_{\mathrm{p}} = p(\mathrm{FM}(\text{I}_{\mathrm{RGB}})), \quad f_{\mathrm{p}} \in \mathbb{R}^{d_p \times h_\mathrm{F} \times w_\mathrm{F}}, \\
f_{\mathrm{DM}} = \mathrm{DM}(\text{I}_{\mathrm{MS}}), \quad f_{\mathrm{DM}} \in \mathbb{R}^{D \times h' \times w'},
\end{gathered}
\end{equation}
where $d_p=4$ is the feature size of the projected FM features (this choice is further analyzed in Section~\ref{sec:feature_size}), $D$ is the feature size produced by DM, and $h_\mathrm{F} \times w_\mathrm{F}$ and $h' \times w'$ are the downscaled feature resolutions produced by the FM and DM, respectively. Typically, $h_\mathrm{F} < h'$ and $w_\mathrm{F} < w'$.

To leverage the benefits of both, the projected backbone features $f_\text{p}$ are upsampled from $h_\mathrm{F} \times w_\mathrm{F}$ to $h' \times w'$ and concatenated with $f_\text{DM}$: 
\begin{equation}
\begin{gathered}
\tilde{f}_{p} = U(f_{p}), \qquad \tilde{f}_{p} \in \mathbb{R}^{d_p \times h' \times w'},\\
f_{\mathrm{fus}} = \mathrm{Concat}(\tilde{f}_{p}, f_{\mathrm{DM}}), \quad
f_{\mathrm{fus}} \in \mathbb{R}^{(d_p + D) \times h' \times w'}.
\end{gathered}
\end{equation}
The concatenated features are then finally passed to our Refinement Module (red in \Cref{fig:structure}) to produce high-resolution segmentation maps:
\begin{equation}
    Z = \mathrm{RM}(f_{\mathrm{fus}}), \quad Z \in \mathbb{R}^{c \times h \times w},
\end{equation}
where $c$ is the number of classes, and $h \times w$ are the dimensions of the original input image.

\subsection{The Detail Module (DM)}

The evaluated FMs poorly model the image details required for effective EO image segmentation, as they are pretrained with a coarse patch size of $16$ typical of ViTs, and with self-supervised objectives that do not directly focus on fine-grained details~\cite{dosovitskiy2021an}. However, convolutional architectures do not suffer from this drawback because they use local kernels that do not incur quadratic memory requirements, thereby allowing smaller input patchification and making them excellent dense local feature extractors. Inspired by \cite{chambon2025naf} and \cite{szegedy2015going}, we propose enhancing existing FMs with a lightweight convolutional Detail Module that improves backbone features during fine-tuning with task-specific, fine-grained information. We present the architecture of the proposed DM in yellow in \Cref{fig:structure}.

DM consists of two identical blocks in sequence, each extracting high-frequency information from the input image. Inspired by \cite{chambon2025naf}, each block is composed of two sub-blocks, which consist of group normalization, a SiLU activation function, and a 3x3 convolution. We then further the design by adding a downsampling layer after each block, reducing the spatial map resolution by a factor of 2 at each step, resulting in a four-times reduction in spatial resolution, i.e.
\begin{equation}
f_{\mathrm{DM}} = DM(I_{\mathrm{MS}}) = D(E_4(E_3(D(E_2(E_1(I_{\mathrm{MS}})))))),
\end{equation}
where $E_1$ and $E_2$ denote the two convolutional stages and $D$ denotes $2 \times$ spatial downsampling. This architecture efficiently extracts dense information from input images with a very small number of parameters, requiring only 484k parameters for a $3 \times 256 \times 256$ RGB input image and 496k parameters for a $13 \times 256 \times 256$ MS input image. Because the module is trainable, it effectively adapts to the specific downstream task while avoiding the expensive backbone training required by traditional fine-tuning approaches. In addition, since its input layer is easily adjustable, it can enhance models that do not process multispectral data (e.g., DINOv3) with multispectral information, which is crucial for tasks such as crop and flood segmentation.

\subsection{The Refinement Module (RM)}

Most related work utilizes a UPerNet segmentation head for feature decoding. This is done by extracting intermediate backbone features, e.g., layers $3$, $5$, $7$, and $11$ from a ViT-based backbone, and passing them to UPerNet. While offering decent segmentation performance, we argue that such a segmentation head is unnecessarily large for most EO segmentation tasks and instead propose a lightweight Refinement Module (RM) that, while small, can jointly process both coarse FM backbone features and high-resolution DM features. Our proposed segmentation head, shown in red in \Cref{fig:structure} is composed of two trainable depth-wise separable blocks~\cite{chollet2017xception}. Each block consists of a grouped convolution, with each input channel receiving its own group, batch normalization, and a ReLU activation, followed by a pixel-wise convolution, and again with batch normalization and ReLU. This is performed twice:
\begin{equation}
    Z = \mathrm{RM}(f_{\mathrm{fus}}) = U(\psi_2(\psi_1(f_{\mathrm{fus}}))),
    \label{eq:rm}
\end{equation}
where $\psi_1$ and $\psi_2$ denote the two depthwise separable blocks. By doing this, we offer a balance between expressiveness and small size. The final prediction $Z$ is upsampled 4 times to the original image resolution, denoted with $U$ in Equation~\ref{eq:rm}.

\subsection{Training setup}

Our DM and RM are trained together in a supervised manner on downstream tasks. To test the method's performance, we enhance two state-of-the-art foundation models. DINOv3~\cite{simeoni2025dinov3} is a recent general FM that excels at optical EO tasks. With a ViT backbone and rough patch size of 16, it is a strong candidate for enhancement using our method. In addition, it accepts only 3 input channels, thereby providing poor multispectral performance, which is another way our method could improve performance. Copernicus-FM~\cite{wang2025towards} is a recent large ViT-based EOFM with multispectral capabilities. Since it also has a patch size of 16, it could be easily enhanced using our method. 
The trainable components of the model are optimized using the pixel-wise cross-entropy loss:
\begin{equation}
    \mathcal{L}_{\mathrm{CE}} = -\frac{1}{HW}\sum_{i,j}\sum_{c=1}^{C}\mathbf{1}[Y_{i,j}=c]\log Z_{i,j,c},
\end{equation}
where $Z_{i,j,c}$ denotes the predicted probability of class $C$ at pixel $(i,j)$. 
During downstream training, we optimize only the parameters of the projection layer $p$, the DM, and the RM, while keeping the pretrained FM backbone frozen.

\begin{table*}[t]
\caption{\textbf{Results on optical and multispectral segmentation datasets}. Methods take as input either 3-channel optical (RGB) bands or multi-channel MS bands. The GB prefix indicates that the dataset is from the GEO-Bench~\cite{lacoste2023geo} benchmark, SpaceNet represents SpaceNetv1~\cite{van2018spacenet}, S1F11 is Sen1Floods11~\cite{bonafilia2020sen1floods11}, Mass. Rds is Massachusetts Roads~\cite{MnihThesis}, and PASTIS is from \cite{garnot2021panoptic}. 
DINOv3-LS is the ViT-L version of DINOv3 pretrained on satellite imagery. All results are expressed in macro mIoU. \textbf{First} and \underline{second} place results are marked. We report the average and variance from 3 runs for our method.}
\centering
\resizebox{\textwidth}{!}{%
\setlength{\tabcolsep}{2pt}
\begin{tabular}{lcccccccc}
\toprule
 & \multicolumn{4}{c}{Optical (RGB)} & \multicolumn{3}{c}{Multispectral} &  \\
\cmidrule(lr){2-5} \cmidrule(lr){6-8}
Model & SpaceNet & Mass. Rds & GB-cattle & GB-pv   & GB-SA-c. & S1F11 & PASTIS & \textit{Average} \\
\midrule
\midrule
\multicolumn{4}{l}{\textit{Fully trainable baseline}} \\
\midrule
U-Net~\cite{ronneberger2015u} & 76.98 & 69.26 & 81.12 & 94.33  & 35.59  & 94.48 & 23.23   & 67.86 \\
\midrule
\midrule
\multicolumn{4}{l}{\emph{FM + UPerNet Decoder}}\\
\midrule
DINOv3-LS~\cite{simeoni2025dinov3} & 78.67 & 60.57 & 72.86 & 94.04   & 33.05 &  88.78 & 16.45 & 63.49 \\
Scale-MAE~\cite{reed2023scale} & 76.24 & 55.97 & 51.66 & 91.45   & 23.13  & 84.77 & 6.70 & 55.70   \\
GFM~\cite{mendieta2023towards} & 77.30 & 48.16 & 62.12 & 93.56   & 29.79  & 85.42 & 18.66 &   59.29 \\
SatDiFuser~\cite{jia2025can} & 77.17 & 53.91 & \underline{82.98} & \textbf{95.30}   & 32.60  & 84.08 & 17.65 & 63.38   \\
CROMA~\cite{fuller2023croma} & 71.82 & 52.99 & 74.37 & 88.00   & 34.27  & 94.16 & 24.66 & 62.90 \\
TerraFM~\cite{danish2025terrafm} & 73.15 & 52.30 & 65.81 & 91.59   & 30.95  & 92.72 & 19.65   & 60.88 \\
\textbf{Cop.-FM}~\cite{wang2025towards} & 74.05 & 48.25 & 63.48 & 92.50  & 34.31  & 92.57 & 19.87   & 60.72 \\
\textbf{DINOv3-B}~\cite{simeoni2025dinov3} & \underline{79.96} & 58.55 & 80.21 & 94.89    & 32.29 & 88.23 & 15.98   & 64.30 \\
\midrule
\midrule
\multicolumn{4}{l}{\emph{Ours (FM + DM + RM)}}\\
\midrule
\rowcolor{blue!10} \textbf{Cop.-FM}~\cite{wang2025towards} & 77.98\tiny$\pm$0.26 \footnotesize$\textcolor{green}{\uparrow}$ \textcolor{green}{3.93} & \textbf{69.87}\tiny$\pm$0.05 \footnotesize$\textcolor{green}{\uparrow}$ \textcolor{darkgreen}{\textbf{21.52}} & 80.71\tiny$\pm$0.08 \footnotesize$\textcolor{green}{\uparrow}$ \textcolor{darkgreen}{\textbf{17.23}} & 92.99\tiny$\pm$0.01 \footnotesize$\textcolor{green}{\uparrow}$ \textcolor{green}{0.49}    & \underline{37.27}\tiny$\pm$0.19 \footnotesize$\textcolor{green}{\uparrow}$ \textcolor{green}{2.96} & \underline{94.70}\tiny$\pm$0.01 \footnotesize$\textcolor{green}{\uparrow}$ \textcolor{green}{2.13} & \underline{26.53}\tiny$\pm$0.03 \footnotesize$\textcolor{green}{\uparrow}$ \textcolor{darkgreen}{6.66}  & \underline{68.58} $\textcolor{green}{\uparrow}$ \textcolor{darkgreen}{7.85} \\
\rowcolor{blue!10} \textbf{DINOv3-B}~\cite{simeoni2025dinov3} & \textbf{80.78}\tiny$\pm$0.01 \footnotesize$\textcolor{green}{\uparrow}$ \textcolor{green}{0.82} & \underline{69.44}\tiny$\pm$0.08 \footnotesize$\textcolor{green}{\uparrow}$ \textcolor{darkgreen}{\textbf{10.89}} & \textbf{84.05}\tiny$\pm$0.01 \footnotesize$\textcolor{green}{\uparrow}$ \textcolor{green}{3.84} & \underline{95.13}\tiny$\pm$0.01 \footnotesize$\textcolor{green}{\uparrow}$ \textcolor{green}{0.24}  & \textbf{39.25}\tiny$\pm$0.16 \footnotesize$\textcolor{green}{\uparrow}$ \textcolor{darkgreen}{6.96} & \textbf{94.76}\tiny$\pm$0.01 \footnotesize$\textcolor{green}{\uparrow}$ \textcolor{darkgreen}{6.53} & \textbf{26.92}\tiny$\pm$0.01 \footnotesize$\textcolor{green}{\uparrow}$ \textcolor{darkgreen}{\textbf{10.94}} & \textbf{70.14} $\textcolor{green}{\uparrow}$ \textcolor{darkgreen}{5.75} \\
\bottomrule
\end{tabular}
}
\label{tab:segmentation} 
\end{table*}

\section{Experiments}
\label{sec:experiments}

The proposed method is evaluated on seven challenging EO segmentation datasets encompassing building, flood, road, and man-made object segmentation spanning optical and MS data. We evaluate numerous recent and established VFMs and EOFMs using UPerNet~\cite{xiao2018unified} with a frozen backbone, and evaluate two, namely DINOv3~\cite{simeoni2025dinov3} and Copernicus-FM~\cite{wang2025towards}, with our DM and RM.

\subsection{Datasets}

The evaluation is performed on seven challenging optical and MS EO segmentation datasets, each selected for distinct properties, namely the importance of detail due to narrow or small structures, or the importance of multispectral data.

\begin{itemize}
    \item \textbf{SpaceNetv1}~\cite{vanetten2019spacenetremotesensingdataset} is a commonly used building footprint segmentation dataset with a Ground Sample Distance (GSD) of 0.5~m. In the full-sized dataset, $5000$ images are used for training. $1000$ for validation, and $1000$ for testing. Images are resized to $224\times224$ pixels during training.

    \item \textbf{Massachusetts Roads}~\cite{MnihThesis} is a road segmentation dataset with a GSD of 1~m. $1108$ images are used for training, $14$ for validation, and $49$ for testing in a resolution of $512\times512$ pixels.

    \item \textbf{GEO-Bench}~\cite{lacoste2023geo} We use three segmentation datasets from the GEO-Bench benchmark suite, two of them optical and one multispectral.
    
    \item \textbf{Sen1Floods11}~\cite{bonafilia2020sen1floods11} is a multispectral flood segmentation dataset composed of $4831$ images of $11$ global flood events in a resolution of $512\times512$ pixels and a GSD of 10~m. However, as only $446$ images are hand-labeled, following the related literature~\cite{Zhang2024A2MAEAS}, we use $252$ for training, $89$ for validation, and $90$ for testing.

    \item \textbf{PASTIS}~\cite{garnot2021panoptic} is a multispectral crop segmentation dataset composed od 10 channel Sentinel-2 imagery in a 128x128 pixel resolution. It contains $20$ classes. 1455 images are used for training, 482 for validation, and 496 for testing.
\end{itemize}

\subsection{Training details}

Following the established setup~\cite{He2021MaskedAA,satmae2022,reed2023scalemae}, all experiments were performed on a Nvidia A100-40 GB GPU with a batch size of $64$ and a learning rate of $10^{-4}$. Fine-tuning was performed for $50$ epochs for all datasets. All datasets use random resized crop, flipping, and photometric distortions as augmentations. Following other literature, we use macro mIoU as the performance metric on all datasets.

\begin{figure*}[t]
  \centering
   \includegraphics[width=\linewidth]{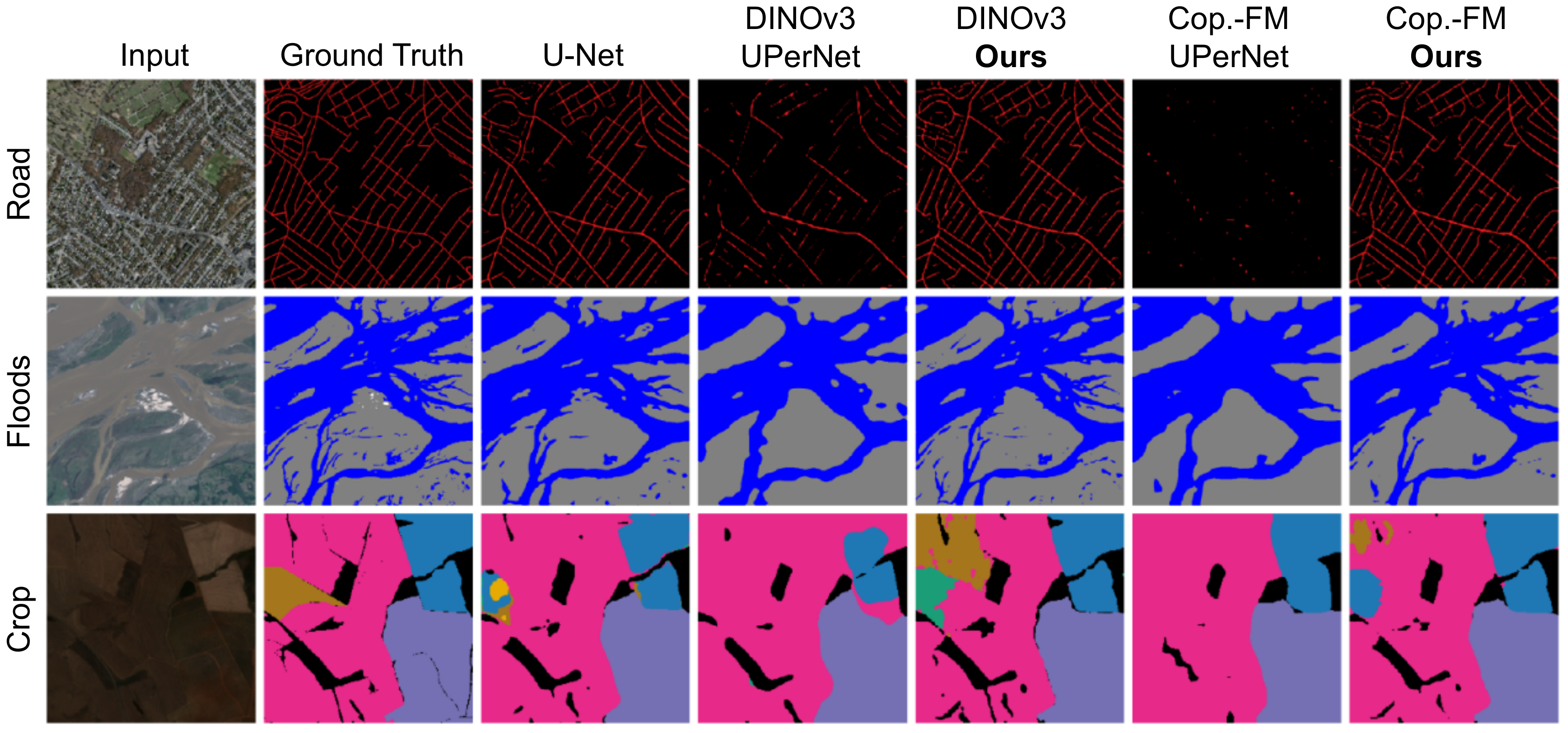}
   \caption{\textbf{Qualitative comparison of FMs enhanced with our method}. For diverse optical and multispectral EO semantic segmentation datasets spanning road, flood, and building segmentation, our method recovers fine details lost by coarse input patchification in FMs and adds missing multispectral information.}
   \label{fig:qualitative}
\end{figure*}

\subsection{Results}

We present semantic segmentation results in \Cref{tab:segmentation}. Our approach significantly improves results for both tested methods on all evaluated datasets, increasing performance on average by 7.85 points for Copernicus-FM and 5.75 points for DINOv3, achieving the highest average performance among tested methods. Notably, on the Massachusetts Roads dataset, a high-resolution road segmentation dataset with many narrow structures, we see the largest improvement, with a significant increase of 21.52 points for Copernicus-FM and 10.89 points for DINOv3, demonstrating the ability of our method to recover lost details from input images. Other large improvements are present in GB-cattle for Copernicus-FM (17.23 points) and PASTIS for DINOv3 (10.94 points). For MS datasets, our method greatly improves DINOv3 results, demonstrating its ability to incorporate MS knowledge into methods that take only optical bands as input.

It is worth noting that our method is outperformed only on the GB-cattle and GB-pv high-resolution datasets by SatDiFuser, a billion-scale diffusion method that performs well at high-resolution optical inputs. It, however, performs poorly on MS data, on which our method excels, and overall outperforms SatDiFuser. It is interesting to note that, on MS datasets, Copernicus-FM outperforms DINOv3 when using only UPerNet, whereas the opposite holds when using our method. This suggests that DINOv3 has a richer feature space, requiring an appropriate decoder and additional high-resolution MS features to recover lost detail and introduce MS information.

\section{Analysis}
\label{sec:analysis}

We demonstrated the effectiveness of our Detail Module (DM) and Refinement Module (RM) on a diverse set of optical and multispectral EO semantic segmentation datasets. To provide more insight into how our method works, we conduct analyses including qualitative results, computational performance metrics, component ablations, low-data experiments, and a failure analysis. All experiments are performed with a frozen DINOV3-B~\cite{simeoni2025dinov3} backbone unless stated otherwise.

\subsection{Qualitative results}

We show qualitative results for DINOv3~\cite{simeoni2025dinov3} and Copernicus-FM~\cite{wang2025towards} with and without our method in \Cref{fig:qualitative}. Our method demonstrates a remarkable ability to recover lost detail in existing FMs that use coarse input patch sizes while adding only a minimal number of parameters, producing sharp segmentation maps across datasets spanning road, flood, and crop semantic segmentation. It also shows the capacity to incorporate multispectral information into methods that take only optical data as input, e.g., DINOv3.

\begin{table}[ht]
\caption{Trainable parameter counts, inference time, memory requirements, and training time for our method and UPerNet~\cite{xiao2018unified} on a frozen DINOv3~\cite{simeoni2025dinov3} backbone.}
\centering
\begin{tabular}{lcc}
\toprule
 & \textbf{Ours} & UPerNet~\cite{xiao2018unified}   \\ 
\midrule
\# of Parameters [M]  & \textcolor{gray}{86.0} + 0.65 & \textcolor{gray}{86.0} + 32.26      \\
Inference [ms]  & 105 &  156  \\
Memory [MB]  & 4855 &  5484  \\
Training time [min] & 33 & 46 \\
\bottomrule
\end{tabular}
\label{tab:computational}
\end{table}

\subsection{Computational performance}
\label{subsec:computational_performance}

To better motivate our method, we compare its performance relative to UPerNet~\cite{xiao2018unified} in \Cref{tab:computational}. We compare their parameter counts, inference times, memory requirements, and training time on a frozen DINOv3-B~\cite{simeoni2025dinov3} backbone with 86M parameters. Testing is performed on a batch of $64$ images at $3 \times 256 \times 256$ resolution for 100 iterations, and results are averaged across all iterations, while training is performed for 50 epochs on an RTX A4500 with the same image and batch size. We see that our method reduces the parameter count of the task-specific part of the model by $>30$x compared to UPerNet, while achieving faster inference times, lower memory consumption, and significantly faster training times, with these benefits being even more pronounced when using pre-computed backbone features. Despite its higher efficiency, our method significantly improves semantic segmentation performance over UPerNet (\Cref{tab:segmentation}).

\begin{table}[ht]
\caption{Component ablation using a frozen DINOv3~\cite{simeoni2025dinov3} backbone. We compare our RM segmentation head against UPerNet~\cite{xiao2018unified}, both without and with our Detail Module (DM).}
\centering
\begin{tabular}{lcccc}
\toprule
DINOv3 & SpaceNet & GB-cattle  & GB-SA-c.  &  S1F11  \\ 
\midrule
RM & 76.59 &  68.90 & 27.20 & 86.51  \\
\rowcolor{blue!10}\hspace{0.5em}{+ DM}   & 80.78 &  84.05 & \textbf{39.25} & \textbf{94.76}  \\
\midrule
UPerNet & 79.96 &  80.21 & 32.29 & 88.23  \\
\hspace{0.5em}{+ DM} & \textbf{81.09} &  \textbf{84.73} & 36.06 &  94.16 \\
\bottomrule
\end{tabular}
\label{tab:components}
\end{table}

\subsection{Component ablation}
\label{subsec:component_ablation}

To demonstrate in more detail how our method improves performance, we perform a systematic component ablation on a subset of optical and multispectral datasets from \Cref{tab:segmentation}. We fine-tune a frozen DINOv3~\cite{simeoni2025dinov3} backbone with a UPerNet~\cite{xiao2018unified} segmentation head and our Refinement Module (RM) head. In \Cref{tab:components}, we see that UPerNet outperforms RM, as expected, given its large number of trainable parameters and its use of features from 4 backbone stages rather than just the last one. We then add the DM module to both UPerNet and RM to enhance backbone features with high-resolution information. Remarkably, this puts our RM's performance on par with UPerNet, despite using $>30$x fewer parameters, demonstrating that our two components work in unison to improve performance.

\begin{table}[ht]
\caption{Ablation of feature spatial resolution ablation on a frozen DINOv3~\cite{simeoni2025dinov3} backbone. We downsample the original image using our Detail Module by the specified amount.}
\centering
\begin{tabular}{lcccc}
\toprule
Res. $\downarrow$ & SpaceNet & GB-cattle & GB-SA-c. &  S1F11 \\ 
\midrule
x2  & 80.38 &  \textbf{84.35} & \textbf{39.49} & 94.60 \\
\rowcolor{blue!10}x4  & \textbf{80.78} & 84.05 &  39.25 & \textbf{94.76} \\
x8  & 80.29 &  81.15 & 39.08 & 93.94 \\
\bottomrule
\end{tabular}
\label{tab:spatial}
\end{table}

\subsection{Spatial resolution ablation}

The high level of detail in our segmentation maps is a key contribution of this paper. We thus examine at what spatial resolution our Refinement Module should process features from the backbone and Detail Module relative to the input image resolution. By default, our DM downsamples images 4 times, and we upsample the backbone features 4 times to match the resolution of the DM features, given a ViT patch size of 16 before passing them to RM. We therefore additionally test features of 2 times higher and 2 times lower resolution, e.g., for an input image of 256x256, we test feature resolutions of 128x128, 64x64, and 32x32. In \Cref{tab:spatial}, we see that at a spatial resolution of 64x64 (4 times downsampling), we achieve high performance. A higher feature resolution does not improve performance while incurring additional computational costs, and performance degrades significantly at lower spatial resolutions. We therefore use a 4 times downsampling of the input image in our main method.

\begin{table}[ht]
\caption{Feature size ablation on features extracted from a frozen DINOv3~\cite{simeoni2025dinov3} backbone. Features are projected to the specified feature dimension $d_p$ from the original size of $768$. We report the average and variance from 3 runs.}
\centering
\begin{tabular}{lcccc}
\toprule
Dim. & SpaceNet & GB-cattle & GB-SA-c. &  S1F11 \\ 
\midrule
1  &  80.30\tiny$\pm$0.08 & 84.09\tiny$\pm$0.01  & 36.95\tiny$\pm$3.72 & 94.82\tiny$\pm$0.09   \\
2  & 80.59\tiny$\pm$0.06 &  83.93\tiny$\pm$0.09 & 39.32\tiny$\pm$0.18 & 94.73\tiny$\pm$0.04  \\
\rowcolor{blue!10}4  & 80.78\tiny$\pm$0.01 &  84.05\tiny$\pm$0.01 & 39.25\tiny$\pm$0.16 & 94.76\tiny$\pm$0.01 \\
8  & 80.93\tiny$\pm$0.20 & 84.23\tiny$\pm$0.13  & 39.07\tiny$\pm$0.27 & 94.74\tiny$\pm$0.17  \\
768  & 	81.04\tiny$\pm$0.04 &  	84.41\tiny$\pm$0.07 & 37.48\tiny$\pm$0.91 & 94.91\tiny$\pm$0.11 \\
\bottomrule
\end{tabular}
\label{tab:feature}
\end{table}

\subsection{Feature size ablation}
\label{sec:feature_size}

We project the DINOv3~\cite{simeoni2025dinov3} patch features from their original $768$-dimensional space to a smaller dimension $d_p$ to reduce memory requirements. We scale the projected features and run three trials for each feature size, reporting the mean and variance in \Cref{tab:feature}. Reducing the DINOv3 patch features to as few as $4$ dimensions leaves performance largely unchanged, and a clear degradation appears only at $2$ dimensions or below.
We hypothesize that, while the $768$-dimensional DINOv3 representation encodes rich general-purpose information, only a subset of it is required for a particular downstream segmentation task, especially when complemented by the task-specific low-level signal provided by our Detail Module. The semantic information that remains useful can therefore be summarized with only a few values per patch. We therefore set $d_p = 4$ for our main method.

\begin{table}[ht]
\caption{Comparison of our Detail Module (DM) against a recent feature upsampler~\cite{walmer2026uplift} and bicubic upsampling using a DINOv3~\cite{simeoni2025dinov3} backbone and our Refinement Module segmentation head.}
\centering
\begin{tabular}{lcccc}
\toprule
Method & SpaceNet & GB-cattle & GB-SA-c. &  S1F11 \\ 
\midrule
\rowcolor{blue!10}\textbf{DM (Ours)} & 80.78 & 84.05  & 39.25 & 94.76 \\
UPLiFT~\cite{walmer2026uplift}  & 78.08 &  79.72 & 29.50 & 87.31 \\
Bicubic  & 76.56 & 68.55  &  27.00 & 86.29 \\
\bottomrule
\end{tabular}
\label{tab:upsample}
\end{table}

\subsection{Feature upsampling comparison}

To compare our method against relevant literature, we compare it against the recent state-of-the-art UPLiFT~\cite{walmer2026uplift} feature upsampler and a bicubic upsampling baseline, which has been shown to commonly outperform feature upsamplers~\cite{chambon2025naf}. For UPLiFT, we extract features using the provided pretrained model, append them to the extracted features from a frozen DINOV3 backbone, then concatenate and pass them to our trainable RM segmentation head. Bicubic upsampling is applied to features from a frozen DINOv3 backbone, then passed to RM. In \Cref{tab:upsample}, we see that our method outperforms competing approaches by a large margin, especially on multispectral datasets (GB-SA-c. and S1F11). Since UPLiFT is trained on ImageNet~\cite{ImageNet}, we suspect it lacks the necessary knowledge to correctly upscale features from EO imagery. In addition, it does not provide multispectral knowledge like our method, since it only takes optical channels as input, as does bicubic upsampling. This demonstrates that simply upscaling existing FM features is not sufficient to significantly improve performance, and that more careful integration and extraction of features are needed.

\begin{table}[ht]
\caption{Low data experiments with frozen DINOv3~\cite{simeoni2025dinov3} and Copernicus-FM~\cite{wang2025towards} backbones using UPerNet~\cite{xiao2018unified} and our method. Low data percentages are chosen so that each dataset has at least 100 images available for fine-tuning.}
\centering
\setlength{\tabcolsep}{2pt}
\begin{tabular}{lcccccccc}
\toprule
 & \multicolumn{2}{c}{SpaceNet} &  \multicolumn{2}{c}{GB-cattle}  &  \multicolumn{2}{c}{GB-SA-c.}  &   \multicolumn{2}{c}{S1F11}  \\ 
 \cmidrule(lr){2-3} \cmidrule(lr){4-5}\cmidrule(lr){6-7}\cmidrule(lr){8-9}
Method &100\%& 10\% &100\%& 20\% &100\%& 10\% &100\%&  40\% \\ 
\midrule
U-Net  &76.98& 72.17 & 81.12& 62.42 & 35.59& 20.64 &94.48 & \textbf{93.58} \\
\midrule
\multicolumn{6}{l}{\emph{UPerNet Decoder}}\\
\midrule
Cop.-FM  &74.05& 72.18 &63.48& 63.59  & 34.31&27.66 &92.57& 86.84 \\
DINOv3 & 79.96&76.22 & 80.21& 59.38 &32.29& 26.26 &88.23&77.20  \\
\midrule
\midrule
\multicolumn{6}{l}{\emph{Ours (DM + RM)}}\\
\midrule
\rowcolor{blue!10} Cop.-FM  &77.25&  74.78 &80.30& 63.76  &37.89& 24.81 &94.71& 90.40  \\
\rowcolor{blue!10} DINOv3 &\textbf{80.78}& \textbf{77.38} & \textbf{84.05}& \textbf{74.77} & \textbf{39.25} & \textbf{27.75} & \textbf{94.76} & 92.87 \\
\bottomrule
\end{tabular}
\label{tab:low_data}
\end{table}

\subsection{Low-data regime}

Labeled EO data is often sparse, so evaluating our method in low-data regimes is crucial to assessing its robustness. To this end, we test both base methods' performance (DINOv3~\cite{simeoni2025dinov3} and Copernicus-FM~\cite{wang2025towards}) using UPerNet~\cite{xiao2018unified}, as well as their performance with the addition of our DM and RM, on a diverse subset of datasets from \Cref{tab:segmentation} with full and reduced fine-tuning data amounts and report results in \Cref{tab:low_data}. Even with the available data greatly reduced, our method improves performance in almost all cases, especially on GB-cattle and Sen1Floods11 for DINOv3, demonstrating its ability to leverage even small amounts of data to enhance FM backbone features. Interestingly, while our method generally greatly improves performance for DINOv3, it struggles in some low-data cases for Copernicus-FM, such as GB-cattle and GB-SA-c. This suggests that the information required for substantial performance improvement in these cases is not readily accessible from the frozen Copernicus-FM representation alone, and that our DM requires sufficient supervision to learn the complementary task-specific features responsible for this improvement.

\begin{figure}[h]
  \centering
   \includegraphics[width=\linewidth]{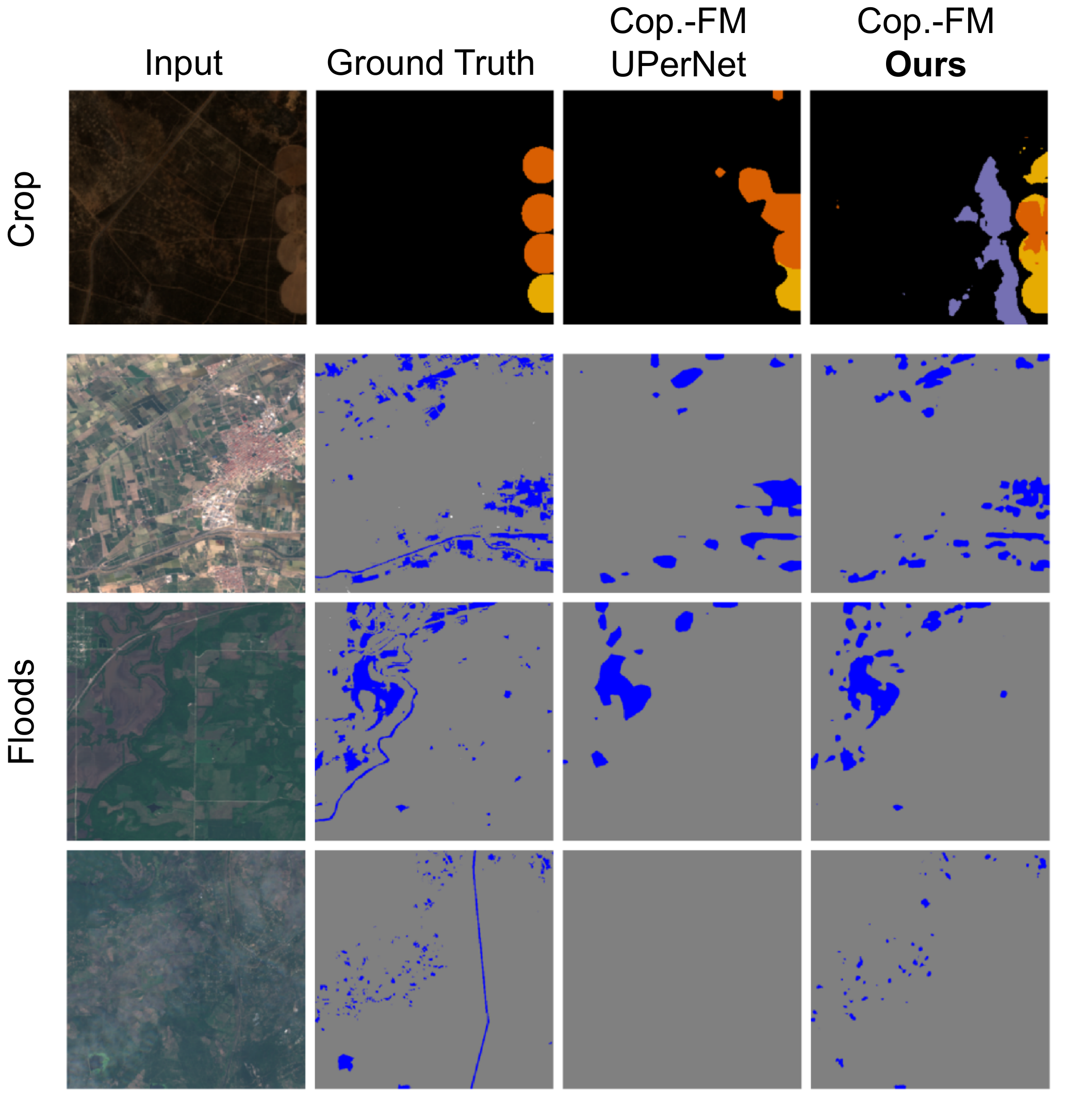}
   \caption{Failure cases for our method and UPerNet on a frozen Copernicus-FM backbone.}
   \label{fig:failure}
\end{figure}

\subsection{Failure analysis}

We conduct a qualitative failure-case analysis of the four datasets used in this section. We found very few cases in which our method performed worse than the baseline, but we present an example in \Cref{fig:failure} for crops and additionally present three examples of a general failure case for floods. In the first case, our method segments additional crops where none are present, unlike the UPerNet version of Copernicus-FM. This can be attributed to the difficulty of crop segmentation and to insufficient guidance from the FM~\cite{wolf2026brewing}, which prevents our model from correctly recovering lost information. In the second case, both our method and UPerNet fail to segment narrow riverine structures present in the ground truth. While our method greatly improves performance in high-resolution scenarios, it remains limited when facing extremely narrow structures, such as small rivers. This is in accordance with qualitative results shown in \Cref{fig:qualitative}, where parts of the road remain missing in the segmentation map, and crops are incorrectly classified. This is to be expected on such difficult tasks.

\subsection{Limitations and future work}

While our experiments demonstrate consistent performance gains across multiple datasets under standard intra-dataset evaluation protocols, we do not evaluate cross-dataset or cross-domain generalization. The current setup does not explicitly assess transfer across sensors, geographic regions, datasets, or acquisition conditions without additional adaptation. Similarly, although the proposed Detail Module can incorporate additional spectral bands unavailable to the foundation model, our experiments focus on spatially aligned bands from the same observation and do not address multi-source fusion across independently acquired sensors or modalities. The scope of this work is instead the efficient adaptation of pretrained foundation models to individual downstream EO tasks. Evaluating cross-domain transfer and extending the approach to heterogeneous multi-source settings remain important directions for future work.

\section{Conclusion}
\label{sec:conclusion}

In this work, we revisited how foundation models should be adapted for Earth observation semantic segmentation. We showed that the standard practice of attaching large hierarchical decoders such as UPerNet to pretrained backbones is often suboptimal for EO semantic segmentation, where fine spatial detail and task-specific information are critical. To address this, we introduced a lightweight adaptation framework comprising the Detail Module (DM) and the Refinement Module (RM) head, which together enhance the backbone features with fine-grained image evidence and efficiently restore spatial resolution.

Extensive experiments across seven optical and multispectral EO segmentation datasets demonstrated that the proposed design consistently outperforms standard UPerNet-based adaptation while requiring more than 30× fewer task-specific parameters. The gains are especially strong on tasks involving thin structures and multispectral cues, showing that effective adaptation depends more on task-aware feature enhancement and efficient upsampling than on increasingly complex decoders. Overall, our results suggest a shift away from heavy decoder-centric pipelines toward lightweight, input-aware adaptation strategies for EO foundation models.

\section*{Acknowledgments}
This work was in part supported by the ARIS research projects J2-60045 and GC-0006, research program P2-0214, the supercomputing network SLING (ARNES, EuroHPC Vega), and through the annual work program of Rudolfovo. 

\bibliography{main}
\bibliographystyle{IEEEtran}

\end{document}